\documentclass[11pt]{article}
\usepackage[preprint]{acl}
\usepackage{times}
\usepackage{latexsym}

\usepackage[T1]{fontenc}

\usepackage[utf8]{inputenc}
\usepackage{csquotes}
\usepackage{microtype}

\usepackage{inconsolata}
\usepackage{graphicx}

\usepackage{booktabs}
\usepackage{amssymb}
\usepackage{placeins}
\title{Keeping Weak Signals in View: A Network-Based Approach to Text Mining for Foresight in Space Research}

\author{Abhinav Dubey \\
  Hertie School of Governance, Berlin \\
  \texttt{ab.dubey@students.hertie-school.org}\\
  \texttt{abhinavv.research@gmail.com}}

\begin{document}
\maketitle
\begin{abstract}
One of the tasks of foresight is to notice early signs of change, and in science these often appear as rare concepts mentioned in only a few papers. Text mining can search far more papers than a human can read, but a concept missing from its list of candidates never reaches the experts who judge what matters. This paper proposes a strategy for validating such lists and a network-based method for recovering rare concepts that foresight studies based on topic modelling can miss. All methods read only space research abstracts from 2010--2015 and use embeddings from a language model trained only on text up to 2015. Each list is compared with a checklist of 975 phrases that were rare in those years and common in 2020--2025. The comparison shows which of these phrases each method would have kept in view at the time, without asking it to predict their growth. Standard BERTopic, a widely used topic modelling method, recovered 1 of the 975 phrases, and a second run on its outlier papers recovered 28. The proposed method, which links similar outlier papers, recovered 45. Phrases were lost when papers were grouped and when descriptive phrases were chosen for each group. Many checklist phrases the proposed method missed ranked just below the chosen ones, so changing how these are selected could recover more.
\end{abstract}

\section{Introduction}

Foresight helps organisations prepare for change while there is still time to act. \citet{martin1995foresight} describes it as a systematic process of looking at the longer-term future of science, technology, the economy and society, in order to identify promising research areas and technologies. One starting point is the weak signal, a term from \citet{ansoff1975managing} for an early and incomplete hint of a possible change.

Horizon scanning is the part of foresight that searches for such hints. \citet{cuhls2020horizon} places it mainly in the first stage of a foresight cycle, where information is gathered before people interpret it, set priorities and act. She also notes that software can help with collecting and scanning, while experts are still needed to filter and interpret. Experts can only interpret what reaches them, so a concept missed during scanning is also missing from the later discussion. \citet{ghaemmaghami2022detecting} note that this list-making step has received little attention.

In scientific literature, a weak signal can be a phrase that appears in only a handful of papers. \citet{ebadi2026wisdom} search for topics that hold a small share of the literature and grow quickly, and \citet{boutaleb2024bertrend} treat weak signals as topics with low but rising popularity. A rare concept may also be a fading idea or a narrow technical term. This paper therefore treats rare concepts as candidates for weak signals and leaves their interpretation to the later stages of foresight.

Topic modelling is a common way to make the list of candidates. It groups papers by theme and describes each group with a few prominent words. Rare concepts can be lost in two ways: their papers may be left without a topic, or the concepts may not be among the words chosen to describe one. This paper asks two questions:
\begin{enumerate}
  \item How many rare concepts that later became common does topic modelling recover from early papers?
  \item Can a network method recover more of them from the papers than topic modelling?
\end{enumerate}

Both questions look back at a period whose later development is now known. Each method receives only the early papers, and its list is then compared with the concepts that became common later. This shows how many of these concepts a scanning team could have noticed at the time. The test concerns detection, which I separate from forecasting in earlier working notes \citep{dubey2026thinking} and discuss in Section~\ref{sec:what-validated}.

The field is space research, which covers technologies, applications, methods and policy issues. In this paper, a \emph{phrase} is a sequence of one to four words that appear next to each other in a title or abstract. A \emph{concept} is an idea, method, technology or issue, such as active debris removal. This paper studies concepts through the phrases that name them. A phrase counts as rare when it appears in one to five of the 81,170 early abstracts.

The paper makes two contributions. The first is a validation strategy for candidate lists, which combines a language model that has not seen the later years, a checklist built from later papers, and a check of where concepts were lost. The second is a network-based method for grouping the papers that topic modelling leaves over.

\section{Related Work}

\paragraph{Text mining in horizon scanning:}
In earlier working notes \citep{dubey2026thinking}, I group computational work in foresight into three areas: detecting early signs, structuring how fields and technologies relate, and exploring possible futures. This paper belongs to the first. \citet{amanatidou2012concepts} distinguish scanning that explores widely without a fixed framework from scanning that starts with a known issue. The methods here support the first kind, where the analyst does not yet know what to search for. The authors also see a basic problem with text mining: because it depends on frequently mentioned terms, the issues it brings up tend to be known already.

\paragraph{Making candidate lists:}
Studies often use frequency limits to keep their lists clean. \citet{krenn2023forecasting} keep a two-word phrase only if it appears in at least six articles. Under such a limit, every rare two-word phrase in this study would be removed at the start. No frequency limit is therefore placed on what a method may list in this study.

\paragraph{Topic modelling and outlier papers:}
BERTopic, developed by \citet{grootendorst2022bertopic}, turns documents into numerical vectors, groups similar ones and describes each group with highly weighted words. Its grouping step, based on \citet{campello2013density}, leaves documents in thinly populated areas without a topic. These are called outlier papers in this study. \citet{ebadi2026wisdom} studies them separately from their main topic results, looking for weak signals.

\paragraph{Finding topics in outlier groups:}
A few recent studies look for topics among the outliers. \citet{ibba2026two} run BERTopic again on the outliers alone in a collection of artificial intelligence publications. This second run placed 12,801 of 15,311 outliers in 131 further topics, some with no counterpart in the first run. \citet{girbacia2026bertopic} group the outliers of a cultural heritage collection with a much smaller minimum size and obtain 67 small topics, mostly on specialised research, with some irrelevant papers. Baseline~2 follows the design of \citet{ibba2026two}, and the proposed method replaces the second run with a network. This paper also tests whether the rare phrases in outlier papers reach the words that describe the groups.

\paragraph{Grouping by links:}
Documents can also be grouped by linking each one to those most similar to it. \citet{altuncu2021graph} build such a network for news articles. \citet{dalmia2021clustering} show that keeping a link only between mutual nearest neighbours, combined with other changes to UMAP, can improve grouping. The proposed method applies this idea to outlier papers, where groups are likely to be small and unrelated papers could easily be joined.

\paragraph{Testing against later publications:}
Literature-based discovery, which looks for undiscovered links between published findings, already uses later papers as evidence. \citet{yetisgen2009new} and \citet{preiss2016effect} check whether links found before a cut-off date appear afterwards. \citet{zhou2026backtrend} apply a similar idea to predicting weak signals. For outliers, \citet{zve2025outliers} find that many news articles without a topic join one once later articles are added, and \citet{zve2026predicting} predict which ones will. This paper uses later evidence at an earlier stage to test whether rare concepts reach the candidate list.

\section{Data and Methods}

\subsection{Data}
The data come from OpenAlex, an open index of scholarly works \citep{priem2022openalex}. English titles and abstracts were selected through 18 OpenAlex topics (Appendix~\ref{sec:appendix}). Search keywords were avoided because keywords chosen today would reflect which concepts later became well known.

The early period, 2010-2015, holds 81,170 papers and is the only material the methods read. The late period, 2020--2025, holds 116,643 papers and is used only to build the checklist.

\subsection{Language model cut-off}
A test on past papers is fair only if the methods know nothing about what came later. A language model trained on recent text may already link concepts that became connected after 2015. \citet{gebhart2026scitbert} address this by training a separate model from scratch for every year from 2013 to 2025, using only documents dated up to that year. The same limit covers each model's vocabulary and the citations used in its final training.

This study uses the 2015 version, SciTBERT-2015-CI, for both baselines and the proposed method. The embeddings, which are the numerical vectors that represent each paper, therefore reflect what was known by the end of the early period.

\begin{figure*}[!t]
  \centering
  \includegraphics[width=\textwidth,height=0.85\textheight,keepaspectratio]{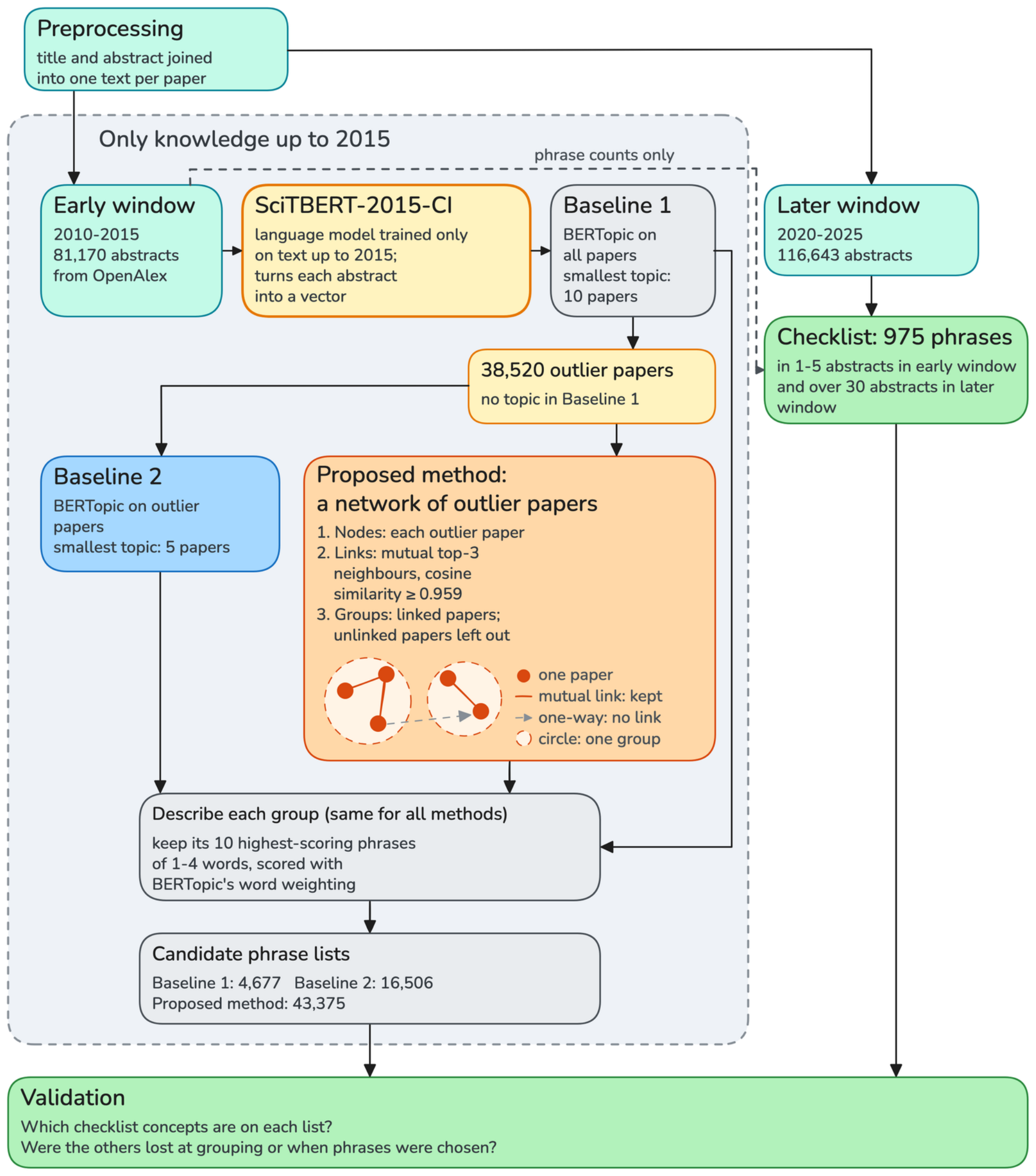}
  \caption{Pipeline of the study.}
  \label{fig:pipeline}
\end{figure*}

\subsection{Grouping the papers}
Baseline~1 is standard BERTopic applied to all early papers, with a minimum topic size of 10. It leaves 38,520 papers without a topic.

Baseline~2 runs BERTopic again on these outlier papers, with a minimum topic size of 5.

The proposed method groups the same outlier papers through a network:
\begin{enumerate}
  \item Duplicate papers are merged, so that a paper and its copy cannot form a group.
  \item Two papers are linked if each is among the other's three most similar papers.
  \item Their similarity must also be higher than that of 95\% of randomly chosen pairs of outlier papers. In this collection, this gives a cut-off of 0.959.
  \item Papers connected by links form a group of two or more. Papers without links are left out.
\end{enumerate}
The method was first run with five neighbours, which placed about half of the outlier papers in one group. The number was then changed to three because of the group sizes.

Similarity is the cosine similarity between the original embeddings. BERTopic reduces the embeddings to five dimensions with UMAP \citep{mcinnes2018umap} and then groups them with HDBSCAN, a clustering method based on density. Both baselines use these steps, and the proposed method uses neither, although the outlier papers it starts from are those left by standard BERTopic.

\subsection{Describing the groups}
Every method describes its groups in the same way, using phrases taken from the titles and abstracts of the papers in each group. A phrase cannot contain very common words, such as \enquote{the} or \enquote{of}, or run across punctuation. Each phrase is scored with class-based term frequency--inverse document frequency (c-TF-IDF), the weighting used in BERTopic. A phrase scores highly when it is frequent in one group and uncommon in the others. This weighting favours phrases that are repeated within a group. It is kept for all methods so that they differ mainly in how they group papers.

From the top 30, a shorter phrase is dropped if a longer one accounts for at least 80\% of its uses. The first 10 remaining phrases are kept as the group's descriptive phrases. In BERTopic, these are the topic words. All descriptive phrases from a method form its candidate list. The list is then cleaned in the same way for every method: different forms of the same phrase, such as singular and plural, are merged, and unsuitable phrases, such as those containing symbols, are removed. The proposed method orders its list in rounds, taking the top phrase of every group, then the second, and so on.

\section{Validation Strategy}

\subsection{What is being validated}
\label{sec:what-validated}
The word \enquote{validation} needs care in foresight. \citet{oreskes1994verification} argue that models of natural systems cannot be fully validated, because those systems are never closed. \citet{muraro2024big} make a related point for foresight: social affairs are open systems, in which variables and possible outcomes change over time. Science and technology are open in a similar way since they develop within such systems. \citet{parker2020model} offers a more workable standard, in which a model is assessed by how fit it is for a particular purpose.

The purpose here is to keep rare concepts available to experts. Validation in this paper means testing whether a candidate list does that. None of the methods claims to predict which concepts will grow, so prediction is outside the test.

Looking back also brings the risk of hindsight. \citet{fischhoff1975hindsight} found that people who knew an outcome overestimated what they would have known without it, and were largely unaware of this. The strategy reduces this risk in three ways: the language model stops at 2015, no search keywords were chosen, and phrases enter the checklist through the same counts and filters, without anyone judging afterwards which developments mattered.

\subsection{Why the descriptive phrases are tested}
A group of papers needs a description before it can serve as a candidate. An analyst who receives only a group must still work out what its papers have in common. A phrase such as \enquote{space sustainability} can be read, searched for and followed over time. Experts can also discuss it in a workshop and compare it with other candidates.

Analysts see a topic mainly through its description. \citet{boutaleb2024bertrend} present each topic through its highest-scoring words, alongside its popularity and generated summaries. The Alan Turing Data Study Group study \citeyearpar{datastudygroup2023}, working with the United Kingdom's Defence Science and Technology Laboratory, labels topics with their top four keywords and also lists their papers. \citet{ebadi2026wisdom} generate labels from randomly selected papers. A rare concept is easily missed in each case, because it has few places among the words and appears in few of the papers. This paper tests the descriptive phrases, because every topic model produces them, while labels and summaries are added later and differ between studies.

Testing only the groups would overlook such losses. A method may bring together the papers on a rare concept and then describe them with broader terms. Testing on groups would give both outlier methods higher scores, but they would be credited with concepts that are missing from the words used to describe the group. The validation therefore scores the descriptive phrases and examines the groups separately.

\subsection{Why a checklist is used}
Evaluating a candidate list requires a reference set. To my knowledge, no established reference set of past weak signals exists for space research. Choosing examples from memory would favour developments that are famous today. Later publications offer evidence that can be collected by a fixed rule: if a phrase was rare in 2010--2015 and common in 2020--2025, a useful early list would ideally have included it.

Timing makes this evidence especially useful. \citet{amanatidou2012concepts} observe that a signal is easy to dismiss while its evidence is weak, and has lost its novelty once the evidence is strong. The checklist returns to the earlier moment and asks whether a method would have shown the concept to an analyst then.

The checklist contains noun phrases of one to four words, collected with patterns adapted from \citet{justeson1995technical}. A phrase is included if it appears in one to five early abstracts and more than 30 late ones. Each phrase therefore grew at least about fourfold as a share of all papers. Common single words, parts of longer checklist phrases and repeated standard text were removed, leaving 975 phrases. \enquote{Jezero crater}, for example, appears in 3 abstracts in the early window and 360 in the later window. It is a crater on Mars with an ancient lake delta, and it became widely studied after it was chosen as the landing site of the Perseverance rover.

The checklist was built without any of the tested methods, and the same one is used for all of them. The limit was lowered from 50 to 30 late abstracts after a first set of results, because the earlier checklist was too small for a stable comparison. \citet{steegen2016increasing} recommend showing how far conclusions depend on such choices in preparing the data. Results for the 306 phrases above the original limit are therefore also reported.

\begin{table*}[!t]
  \centering
  \resizebox{\textwidth}{!}{%
  \begin{tabular}{lrrrr}
    \toprule
    \textbf{Method} & \textbf{Candidate} & \textbf{Recovered} & \textbf{Share} & \textbf{Recovered} \\
     & \textbf{phrases} & \textbf{(of 975)} & \textbf{(95\% interval)} & \textbf{(of 306)} \\
    \midrule
    Baseline 1 & 4,677 & 1 & 0.1\% (0.0--0.3) & 0 \\
    Baseline 2 & 16,506 & 28 & 2.9\% (2.0--3.9) & 12 \\
    Proposed method, same length as Baseline 2 & 16,506 & 19 & 1.9\% (1.1--2.9) & 7 \\
    Proposed method, full list & 43,375 & 45 & 4.6\% (3.4--6.1) & 20 \\
    \bottomrule
  \end{tabular}}
  \caption{Checklist phrases recovered.}
  \label{tab:recovered}
\end{table*}

\subsection{How the descriptive phrases and the checklist work together}
Each group is turned into descriptive phrases, and the checklist is a set of phrases with a known later history, so comparing the two directly shows whether a method recovered a phrase while it was still rare. Without descriptive phrases, a group could not be compared with the checklist in this way, and without the checklist, there would be no outside evidence of which descriptive phrases became common.

The comparison also shows where a missing phrase was lost. If no two of its papers were placed in the same group, the loss occurred at grouping. If at least two were grouped and the phrase is still missing from the list, it was lost when the descriptive phrases were chosen.

Descriptive phrases are not limited to noun phrases, although the checklist is. Limiting them in the same way may raise the scores partly by design, because the lists would then resemble the checklist more closely.

\subsection{Scores}
A checklist phrase counts as recovered when it appears among a method's candidate phrases. The main score is the share of checklist phrases that a method recovers. Phrases match if they differ only in capital letters, plurals, hyphens or spacing. A longer list has more chances to match, so the proposed method is also scored at the length of Baseline~2's list.

A second analysis follows the 409 checklist phrases that appear in at least two outlier papers. It checks whether a group holds at least two of a phrase's papers, and whether the phrase is then recovered. This analysis, along with the study of examples and rankings, was added after the main results and is exploratory.

\section{Results and Discussion}

\subsection{Groups and lists}
The proposed method formed more and smaller groups than either baseline, which also gave it the longest list (Table~\ref{tab:groups}). Nearly half of its candidate phrases, about 21,000, appear in only one to five early papers, compared with about a third of Baseline~2's, or 5,600.

\begin{table}[!ht]
  \centering
  \resizebox{\columnwidth}{!}{%
  \begin{tabular}{lrrr}
    \toprule
     & \textbf{Base. 1} & \textbf{Base. 2} & \textbf{Proposed} \\
    \midrule
    Groups & 791 & 2,418 & 5,751 \\
    Median group size & 29 & 8 & 3 \\
    Largest group & 814 & 594 & 124 \\
    Candidate phrases & 4,677 & 16,506 & 43,375 \\
    Phrases in 1--5 early papers & 7\% & 34\% & 49\% \\
    \bottomrule
  \end{tabular}}
  \caption{Groups and lists.}
  \label{tab:groups}
\end{table}

Most of these rare phrases are not on the checklist, which includes only phrases that later became common. Though it is very much the possibility that some may have grown more slowly, grown under different wording or not grown yet. Others may be narrow terms or unhelpful word combinations, which the checklist cannot tell apart.

\subsection{Checklist phrases recovered}
Standard topic modelling missed almost all of the checklist phrases (Table~\ref{tab:recovered}). Standard BERTopic recovered one of the 975, \enquote{MICADO}, an instrument for a large telescope, although 766 of the 975 phrases had at least one paper inside its topics. This limitation is partly rooted in the design of standard BERTopic: topics must contain at least 10 papers, making it difficult for concepts appearing in only a handful of papers to shape topic descriptions. More common terms are therefore likely to take the available places. \enquote{Mega constellation}, for example, appeared in one early abstract, which was placed in a topic described by general terms such as \enquote{debris} and \enquote{collision}. Studies that use topic words to compile candidate lists inherit this limitation.

The proposed method captures more rare phrases overall. Baseline~2 recovered 28 phrases and the proposed method 45, although from a longer list. At the length of Baseline~2's list, it recovered 19. Together, the two methods recovered 59 phrases from the standard BERTopic outliers. Even though these outlier papers were not especially rich in rare concepts. Outliers made up 47.5\% of all early papers and 47.9\% of the mentions of checklist phrases. But the value of these papers lies in giving concepts a second chance to be recovered.

The two methods shared 14 phrases, such as \enquote{Jezero crater}, \enquote{very low Earth orbit} and \enquote{planetary protection policy}. Another 14 were recovered only by Baseline~2, and 31 only by the proposed method. Table~\ref{tab:types} groups these by type, such as missions or methods, according to how the early papers used them. Baseline~2 added several missions and instruments, such as \enquote{WISPR}, a camera on a solar probe. About half of the proposed method's additions refer to methods or technologies, such as \enquote{multi-agent reinforcement learning}, \enquote{agile Earth observation satellite} and \enquote{solid fuel ramjet}. It also added more general wording, such as \enquote{lower latency}.

\begin{table}[!ht]
  \centering
  \resizebox{\columnwidth}{!}{%
  \begin{tabular}{lrr}
    \toprule
     & \textbf{Baseline 2} & \textbf{Proposed} \\
     & \textbf{only} & \textbf{only} \\
    \midrule
    Missions and instruments & 5 & 4 \\
    Methods and technologies & 3 & 16 \\
    Law and society & 2 & 0 \\
    General wording & 0 & 8 \\
    Different or unclear meaning & 4 & 3 \\
    \midrule
    Total & 14 & 31 \\
    \bottomrule
  \end{tabular}}
  \caption{Phrases recovered by only one of the two outlier methods. Phrases such as, \enquote{Multi agent reinforcement learning} and its abbreviation \enquote{MARL} are counted separately, as in the checklist.}
  \label{tab:types}
\end{table}

Some matches share only the spelling. For example, \enquote{MMX} refers to a \enquote{MiniMax} estimation approach in its early window and mostly to the Martian Moons eXploration mission in the later window. \enquote{Borisov} is an author's name in the early window and mostly an interstellar comet in the later window. Table~\ref{tab:types} places 4 of Baseline~2's 14 phrases and 3 of the proposed method's 31 in the category of different or unclear meaning. Many of these are abbreviations or names, which are easily reused. The problem begins with the checklist, which counts words and cannot tell whether they still mean the same thing. For foresight, a rare phrase is therefore only a pointer, and an analyst needs to read the papers behind it before treating it as a weak signal.

\subsection{Where phrases were lost}
Most phrases were lost at grouping. For 70 of the 409 phrases, the proposed method placed at least two of the papers mentioning the phrase in the same group, against 57 for Baseline~2 (Table~\ref{tab:steps}). The difference is small between the methods, and the 95\% intervals overlap (13.8--21.1\% and 10.9--17.6\%). Each paper is placed by the overall content of its abstract, and a rare concept may be only a small part of it, especially when it has not yet formed a subject of its own.

\begin{table}[!h]
  \centering
  \small
  \begin{tabular}{lrr}
    \toprule
     & \textbf{Base. 2} & \textbf{Proposed} \\
    \midrule
    Phrases in $\geq$2 outlier papers & 409 & 409 \\
    $\geq$2 papers in the same group & 57 (13.9\%) & 70 (17.1\%) \\
    Phrases then recovered & 7 (1.7\%) & 13 (3.2\%) \\
    \bottomrule
  \end{tabular}
  \caption{Phrases kept at each step.}
  \label{tab:steps}
\end{table}

The groups holding these phrases were smaller in the proposed method, with a median of 6.5 papers against 17. \enquote{Jezero crater} shows what a small group can offer. Two of its three early papers were outliers, and the proposed method placed both in a group of four, where it was the highest-ranked descriptive phrase. Baseline~2 separated them into groups of 20 and 11 papers, and the phrase was among the descriptive phrases of the smaller one.

Other phrases were lost when descriptive phrases were chosen, often narrowly, when only 10 phrases are kept to describe each group. Including more phrases would recover some of them but also lengthen the candidate list. The proposed method placed the papers of 70 phrases together but recovered only 13, so 57 were lost here. Though many came close: at least 26 of the 57 were among the 30 highest-scoring phrases of their group. \enquote{Space sustainability}, for example, came eleventh in a group of 20 papers and missed the list by one place. The group was described with terms such as \enquote{governance}, \enquote{space debris} and \enquote{space security}, so the wider subject was visible, but the exact phrase was not.
Near misses were rarer in Baseline~2. It lost 50 phrases at this step, and only 6 of them were among the 30 highest-scoring phrases of their group.

Many recovered phrases came from a single paper. For 32 of the proposed method's 45 phrases and 21 of Baseline~2's 28, the group that recovered the phrase held only one paper mentioning it. These groups had usually formed around another subject, and the phrase was recovered because it was distinctive within the group. In the early window, a phrase is often present in only one paper of a group, which fits an early stage of research, when a few papers may use a new term while working on different subjects.

\subsection{Other variants of proposed methods}
Two variants were run after the main results, to see how linking and grouping affect what is recovered. The first used a locally adjusted cosine similarity \citep{conneau2018word}, which lowers the similarity of papers that are close to many others. It joined 56\% of the outlier papers into one group and recovered 18 checklist phrases. The second used the same links but formed groups with the Leiden method \citep{traag2019louvain}, which separates weakly connected papers by splitting the group when only a few links hold its parts together. It recovered 19, against 45 for the proposed method. It placed the papers of more phrases together, 100 against 70, but in much larger groups, and only 7 of these phrases were then recovered. When Leiden was applied to the links of the proposed method without local adjustment, the groups stayed exactly the same.

\subsection{What this means for foresight}
\citet{amanatidou2012concepts} warn that text mining tends to bring up issues that are already known, because it depends on frequently mentioned terms. And the results from this study provide a measured example of that. A scanning team using standard BERTopic on the 2010--2015 papers would have seen 1 of the 975 checklist phrases among its topic words. Many of the others were in papers the team already had, so part of this loss can be reduced by changing how the list is made and read. A team could take the following practical steps:
\begin{enumerate}
  \item \textbf{Keep the outlier papers:} Papers without a topic are easily discarded, yet 59 checklist phrases were recovered from them.
  \item \textbf{Use more than one method:} The two outlier methods shared only 14 of these 59 phrases. Baseline~2 added several missions and instruments, while the proposed method added more methods and technologies.
  \item \textbf{Look below the cut-off:} Many of the phrases that the proposed method missed ranked just below the cutoff kept for each group, so a team can look further down the ranking.
  \item \textbf{Narrow by subject:} These steps make the list longer, and even the shorter outlier list holds more than 16,000 phrases. A team can start with the groups close to its field and read the papers behind the promising phrases, since a phrase alone can mislead. Narrowing by frequency would remove the rare phrases again.
\end{enumerate}

A recovered concept still needs expert judgement. The list cannot show whether a concept is important, desirable or relevant to policy.

\section{Limitations}

\paragraph{Gap in data selection:}
The study covers abstracts, one field, one language model and one pair of periods. Although the language model was cut off at 2015, the OpenAlex assigned its topics later, which may affect which early papers were selected.

\paragraph{Imperfect checklist:}
Later frequency says little about importance, and some general phrases were still in the checklist after manual cleaning. The same idea/concept in different words is missed, while matching spelling can hide a change in meaning. The checklist also holds only noun phrases, while descriptive phrases can be any run of one to four words, so the two do not match perfectly. Noun phrases are still a reasonable stand-in, because concepts are usually named with them and every method is compared with the same checklist.

\paragraph{Growth-only inclusion:}
The checklist can show what a list missed, but it cannot show that the other phrases on a list are worthless. \citet{vanraan2004sleeping} describes papers that go unnoticed for a long time and then suddenly attract attention, and calls them \enquote{Sleeping Beauties}. \citet{ke2015defining} studied 22 million papers over more than a century to measure how common such delayed recognition is. A concept that was still rare in 2025 may follow the same path.

\paragraph{Rarity as just frequency:}
Rarity is defined by the number of abstracts that mention a phrase, and the weighting used to describe groups favours repeated phrases. Frequency therefore shapes the final list even though the grouping does not use it.

\paragraph{Comparison limits:}
The results do not show that linking similar papers is what brings more checklist phrases onto the list, since the proposed method also produces more groups and a longer list. The scores also do not measure how many unhelpful phrases each list contains. The proposed method also differs from Baseline~2 in two ways, since it skips UMAP and uses links in place of HDBSCAN, and the effect of each was not separated.

\section{Future Work}
Future work could improve each step of the pipeline. The clearest place to start is full papers, which would show concepts that abstracts leave out. The way descriptive phrases are chosen could also change, since the current weighting rewards repetition and works against rare concepts. Phrases could instead be scored by how distinctive they are in the whole collection or by how unusual their context is.

Linking could use sentences or phrases in place of whole abstracts, so that papers sharing a rare concept can be grouped even when their main subjects differ. Other signals, such as shared references, could be added to text similarity.

The checklist could merge different wordings of the same concept, separate different meanings of the same phrase, and be reviewed by experts. The validation could also take a different form altogether. Repeating the test on other periods and fields would show whether the results hold beyond this collection.

\section{Conclusion}
Most rare concepts that later became common were lost while the candidate list was being made. Standard topic modelling left almost all of the rare concepts out of view, even when their papers were inside its topics. An attempt to recover from these papers it set aside brought some of them back, and linking similar papers recovered the most, at the cost of a longer list to review. The validation strategy traced these losses to two steps: grouping papers and choosing the phrases that describe each group. For foresight, these technical steps matter because they decide what experts get to see. Keeping rare concepts in view leaves the judgement of what matters to the experts.

\section*{Statements}

\paragraph{Authorship:} The author designed the study, collected and prepared the data, ran the analysis and wrote the paper.

\paragraph{Code and data:} The code is available at \url{https://github.com/notsodubeyous/concept-sieve-for-foresight}. The data come from OpenAlex, which is openly licensed.

\paragraph{Use of artificial intelligence tools:} Claude (Anthropic) was used to summarise related literature, help write and debug the code, prepare Python script for figure(s), and edit text. The author decided on the design and final wording and takes full responsibility for the content.

\paragraph{Research integrity:} The checklist was built without any of the tested methods. The number of neighbours and the checklist limit were changed after early results had been seen, and both changes are reported. All cited works were checked against their original sources.

\paragraph{Ethics:} The study uses only titles and abstracts of published papers. It involves no human participants and collects no personal data beyond what OpenAlex lists publicly.

\bibliography{custom}

\appendix
\section{Selection of papers}
\label{sec:appendix}
Papers were selected from OpenAlex by their primary topic: a paper was included if its primary topic was one of the 18 in Table~\ref{tab:topics}. Only English-language articles, conference papers, reviews, preprints and book chapters were kept. Records from the Technical Reports Server of the National Aeronautics and Space Administration (NASA) were excluded, because their publication years were found to be wrong in some cases. No search keywords were used.

\begin{table*}[!ht]
  \centering
  \small
  \begin{tabular}{lll}
    \toprule
    \textbf{Group} & \textbf{ID} & \textbf{Topic name} \\
    \midrule
    Space sector & T11082 & Spacecraft Dynamics and Control \\
     & T12042 & Satellite Communication Systems \\
     & T12449 & Spacecraft Design and Technology \\
     & T12717 & Space exploration and regulation \\
     & T12513 & Rocket and propulsion systems research \\
     & T11701 & Space Satellite Systems and Control \\
     & T12005 & Spaceflight effects on biology \\
     & T14214 & Space Exploration and Technology \\
     & T13436 & Space Technology and Applications \\
    \midrule
    Solar System, Sun and ionosphere & T10406 & Planetary Science and Exploration \\
     & T10325 & Astro and Planetary Science \\
     & T10251 & Solar and Space Plasma Dynamics \\
     & T10159 & Ionosphere and magnetosphere dynamics \\
    \midrule
    Satellite navigation & T10655 & GNSS positioning and interference \\
    \midrule
    Astronomical observation & T12917 & Astronomy and Astrophysical Research \\
     & T12450 & Radio Astronomy Observations and Technology \\
     & T12788 & Space Science and Extraterrestrial Life \\
     & T14163 & Astronomical Observation, Astrometry and Optical Position Sensing \\
    \bottomrule
  \end{tabular}
  \caption{OpenAlex topics used.}
  \label{tab:topics}
\end{table*}

Six topics were excluded because they cover stars, galaxies and high-energy astrophysics: Stellar, planetary, and galactic studies (T10039); Galaxies: Formation, Evolution, Phenomena (T10026); Astrophysics and Star Formation Studies (T10477); Astrophysical Phenomena and Observations (T10744); Pulsars and Gravitational Waves Research (T10463); and Gamma-ray bursts and supernovae (T11323).

\end{document}